\documentclass[letterpaper, 10 pt, conference]{ieeeconf}  
\IEEEoverridecommandlockouts                        
\usepackage[skip=2pt]{caption}
\usepackage{cite}
\usepackage{subcaption}
\usepackage{amsmath}
\usepackage{amssymb}
\usepackage{algorithm}
\usepackage{algpseudocode}
\usepackage{graphicx}
\usepackage{booktabs}
\usepackage{multirow}
\usepackage{xcolor}
\newtheorem{assumption}{Assumption}
\newtheorem{lemma}{Lemma}
\graphicspath{ {./final_images/} }

\begin{document}

\title{\bf Posterior Structure-Guided Receding-Horizon Planning \\ for Wildland Fire Monitoring\\
\thanks{M. Kumar and B. Ford acknowledge support for this work from the National Science Foundation (NSF) award No. 2132798 under the NRI 3.0: Innovations in Integration of Robotics Program. F. Guo acknowledges support from the Fulton Graduate Fellowship at Arizona State University.}
}
\author{
\authorblockN{Fangrui Guo and Xi Yu}
\authorblockA{\textit{School of Manufacturing Systems and Networks} \\
\textit{Arizona State University}\\
Mesa AZ, USA \\
fangruig@asu.edu, xyu@asu.edu}
\and
\authorblockN{Bryce Ford and Mrinal Kumar}
\authorblockA{\textit{Mechanical and Aerospace Engineering} \\
\textit{The Ohio State University}\\
Columbus OH, USA \\
ford.1009@osu.edu, kumar.672@osu.edu}
}
\maketitle

\begin{abstract}
Monitoring an active wildland fire requires timely sensing decisions,
but predicting uncertainty during planning can be computationally
expensive. This paper presents a posterior-structure-guided
receding-horizon planner that retains multi-step motion lookahead
without additional planning-time ensemble rollout. The posterior
temperature ensemble of an ensemble Kalman filter is aggregated onto
a coarse planning grid, and thresholded trace-normalized
cross-covariance magnitudes define non-traversable shortcuts that
augment the motion graph. The local clustering coefficient of the
augmented graph quantifies covariance-supported neighborhood closure
and, combined with visitation history, defines a structural sensing
heuristic. Structural scores are fixed within each planning call and
recomputed at each replanning event. In closed-loop simulations of
two wildfire scenarios, the proposed method achieves lower
fire-region root-mean-square error and higher ignition-region sensing
rates than a multi-step forecast-variance planner while requiring
over two orders of magnitude less planning time per simulation
iteration, although the baseline retains a lower field-error norm.
The proposed method also attains lower estimation errors than myopic
greedy and posterior-variance (PV) planners, whereas PV offers lower
planning time and slightly higher ignition-region sensing rates.
\end{abstract}

\section{INTRODUCTION}
Wildfire monitoring with uncrewed aerial systems (UAS) is an active sensing problem. The fire evolves over a large spatial domain, whereas each airborne measurement covers only a limited field of view. Infrared-equipped UAS provide a practical means of acquiring timely observations without exposing human operators to hazardous conditions \cite{merino2012uas,casbeer2005forest}. However, estimating the evolving fire state remains challenging because of coupled nonlinear processes involving combustion, heat transfer, and atmosphere--fire interactions \cite{mandel2008wildland,mandel2009fires}. Effective monitoring therefore requires selecting sensing locations that improve the fire-state estimate \cite{bailonruiz2022realtime}. The value of an observation depends on the current belief about the fire state, including its uncertainty. Each measurement updates this belief and can change the value of subsequent observations, making the sequence of sensing locations an integral part of the estimation problem.

Existing wildfire monitoring methods increasingly combine state estimation and fire-spread prediction to guide sensing \cite{pham2020distributed,Seraj2020WildfireActiveSensing,seraj2022multiuav}. Bailon-Ruiz et al. use fire-spread forecasts to construct UAS observation trajectories \cite{bailonruiz2022realtime}, while Seraj et al. infer propagation dynamics for time-extended multi-UAS coordination \cite{seraj2022multiuav}. Most directly related is our prior work, which combines an advection–reaction–diffusion wildfire model, an Ensemble Kalman Filter (EnKF)~\cite{evensen1994sequential}, and graph-based UAS path planning driven by predicted marginal temperature variances at the planning nodes. The ensemble provides a representation of state uncertainty, and propagating it over the planning horizon provides model-based predictions of future uncertainty\cite{Ford2025WildlandFireMonitoring}. However, constructing these forecast-based sensing rewards requires additional planning-time ensemble rollout beyond routine state estimation, introducing a substantial computational burden.

This cost reflects a broader trade-off in informative path planning. Myopic sensing policies select the next observation using an immediate objective and can offer low online computation, but may overlook longer-term sensing benefits~\cite{Lodel2022Where}. Non-myopic planners account for the information value of sensing sequences, but evaluating prospective actions can be computationally demanding~\cite{Kantaros2019NonMyopic}. Existing belief-space methods reduce this burden through covariance factorisation, incremental covariance updates, and belief sparsification, which simplify these computations~\cite{Prentice2009BeliefRoadmap, Kopitkov2019IncrementalCovariance, Elimelech2022BeliefSparsification}. Topological methods use the structure of future posterior factor graphs to rank candidate actions~\cite{Kitanov2024TopologicalBSP}, while adaptive reward bounds reduce the cost of evaluating belief-dependent objectives~\cite{Zhitnikov2025NoCompromise}. These methods use action-dependent representations or evaluations of future beliefs, even when explicit belief propagation or exact reward computation is avoided. This motivates retaining multi-step motion lookahead while constructing sensing rewards directly from the current posterior, without additional planning-time ensemble rollout.

Our key idea is to extract more planning information from a single
posterior snapshot. Atanasov et al. minimize the log-determinant of the terminal estimation covariance~\cite{Atanasov2014InformationAcquisition}, while Kantaros et al. minimize the cumulative sum of covariance determinants subject to a terminal uncertainty constraint~\cite{Kantaros2019NonMyopic}. These formulations assess candidate sensing sequences using path-dependent covariance predictions. Here, we use the cross-regional covariance structure of the current EnKF posterior to construct a structural sensing reward. Posterior cross-covariance captures statistical coupling between
spatially separated regions, which can arise when they respond to
shared uncertainty in wind forcing. Positive values indicate that
temperature deviations tend to vary in the same direction across
ensemble members, whereas negative values indicate opposite deviations.
Under a linear-Gaussian update with a scalar observation, the variance reduction induced in a coupled region depends on the squared cross-covariance and is therefore insensitive to its sign. Motivated by this sign symmetry, we encode large posterior covariance magnitudes as non-traversable shortcut edges that augment the four-neighbor motion graph. The resulting structure provides a sensing heuristic rather than an estimate of variance reduction.

To convert this coupling structure into sensing priorities, we use the local clustering coefficient (LCC), a computationally inexpensive graph statistic. It measures the fraction of neighbor pairs that are connected. Since the four-neighbor motion graph has zero local clustering, nonzero LCC reflects clustering introduced by covariance shortcuts. Higher LCC values give greater structural sensing priority to regions with densely interconnected neighborhoods formed jointly by spatial adjacency and posterior coupling. This score is combined with a visitation factor that reduces the priority of recently visited waypoints. At each replanning instant, the planner evaluates candidate paths spanning \(h\) waypoint transitions on the physical motion graph using their cumulative sensing reward. Throughout this search, the covariance-augmented graph and LCC scores remain fixed, while visitation weights depend on candidate arrival times and recorded visit history. The planner executes the first transition of the selected path. Measurements acquired during execution are assimilated by the EnKF, and the covariance-augmented graph is reconstructed from the updated posterior at the next replanning event.

The main contributions of this work are as follows:

\begin{enumerate}
\item We develop a posterior-driven receding-horizon sensing framework
that constructs rewards from a single measurement-updated EnKF posterior, retaining multi-step motion lookahead without additional planning-time ensemble rollout.

\item We introduce a covariance-augmented sensing graph whose non-traversable shortcuts encode strong posterior
cross-covariance magnitudes. An LCC-based utility combines local clustering with visitation history to guide sensing under physical motion constraints.

\item We show in closed-loop simulations of two wildfire scenarios
that the proposed method achieves lower fire-region
root-mean-square error (RMSE) and higher ignition-region sensing
rates than the multi-step forecast-variance baseline with over two
orders of magnitude less planning time, although the baseline
retains a lower field-error norm. The proposed method also achieves
lower field-error norm and RMSE than the myopic and
posterior-variance (PV) planners, whereas PV is faster and achieves
a slightly higher ignition-region sensing rate.

\end{enumerate}

\section{Problem Formulation}
\label{sec:problem}

We consider active wildland-fire monitoring by a single UAS whose measurements are assimilated by an ensemble Kalman filter (EnKF). At each replanning event, the UAS selects a finite-horizon sensing path based on the currently available state estimate.

\subsection{Wildfire State, Measurements, and Posterior}

Let $n\in\mathbb{Z}_{\geq 0}$ index the field and estimator updates.
On a spatial grid with $N_f$ cells, define the wildfire state as
\begin{equation}
    x_n
    =
    \begin{bmatrix}
    T_n^\top & Y_n^\top & w_n^\top
    \end{bmatrix}^{\!\top}
    \in\mathbb{R}^{2N_f+2},
\label{eq:wildfire_state}
\end{equation}
where $T_n,Y_n\in\mathbb{R}^{N_f}$ denote the temperature and
remaining-fuel fields, and $w_n\in\mathbb{R}^{2}$ denotes the
atmospheric wind state. The state evolves according to the nonlinear
advection--reaction--diffusion (ARD) process model

\begin{equation}
    x_{n+1}
    =
    F(x_n)+q_n,
    \qquad
    q_n\sim\mathcal{N}(0,Q_n),
\label{eq:gt_dynamics}
\end{equation}
with $F(\cdot)$ following the wildfire model described
in~\cite{Ford2025WildlandFireMonitoring}.

At the known UAS position $p_n\in\mathbb{R}^{2}$, the measurement model is
\begin{equation}
y_n
=
\mathcal{H}_{p_n}(x_n)+\nu_n,
\qquad
\nu_n\sim\mathcal{N}(0,R_n),
\label{eq:measurement_model}
\end{equation}
where $y_n\in\mathbb{R}^{m_n}$ is the measurement vector and
\begin{equation}
\mathcal{H}_{p_n}:
\mathbb{R}^{2N_f+2}
\rightarrow
\mathbb{R}^{m_n}
\end{equation}
represents the local temperature sensing footprint and wind
observation.

Let $k\in\mathbb{Z}_{\geq0}$ index replanning events, and let $t_k$
denote the corresponding wildfire time index. The EnKF architecture
follows~\cite{Ford2025WildlandFireMonitoring,evensen1994sequential}.
The measurement-updated ensemble available at event $k$ is
\begin{equation}
    \mathcal{B}_k
    :=
    \left\{
    \xi_{t_k}^{(i),+}
    \right\}_{i=1}^{N_e},
\label{eq:posterior_belief}
\end{equation}
where $N_e$ is the ensemble size and $\xi_{t_k}^{(i),+}$ is the
$i$th posterior ensemble member after assimilating measurements
through $t_k$. Thus, $\mathcal{B}_k$ is the current posterior snapshot
available to the planner.

\subsection{Motion and Replanning Model}

UAS motion is represented by a fixed undirected graph
$G_b=(V,E_b)$, where $V$ is the set of sensing waypoints and
$E_b$ contains physically feasible transitions. Let $s_k\in V$
denote the UAS waypoint at replanning event $k$, and let $d(u,v)>0$
denote the travel time associated with $\{u,v\}\in E_b$, expressed
in the same time units as $t_k$.

For a planning horizon $h\in\mathbb{Z}_{>0}$, define the feasible
path set
\begin{equation}
\begin{aligned}
\Pi_h(s_k):=\bigl\{&
(v_1,\ldots,v_h)\in V^h :\\
&v_0=s_k,\;
\{v_{j-1},v_j\}\in E_b,\\
&j=1,\ldots,h
\bigr\}.
\end{aligned}
\label{eq:feasible_paths}
\end{equation}
Hence, $h$ denotes the number of future graph transitions considered
by the planner.

For a candidate path
$\pi=(v_1,\ldots,v_h)\in\Pi_h(s_k)$, the arrival time at its
$j$th waypoint is
\begin{equation}
t_{k,j}
=
t_k+
\sum_{b=1}^{j}
d(v_{b-1},v_b),
\qquad
v_0=s_k.
\label{eq:arrival_time}
\end{equation}

Let $\tau_k(v)$ denote the most recent time at which waypoint
$v\in V$ was visited. The controller operates in receding-horizon
fashion: an $h$-step path is evaluated, but only the first waypoint
of the path returned by the online planner,
$\widehat{\pi}_{k,h}\in\Pi_h(s_k)$, is committed,
\begin{equation}
a_k
=
[\widehat{\pi}_{k,h}]_1.
\label{eq:committed_waypoint}
\end{equation}
Measurements acquired during execution are assimilated by the EnKF,
and the resulting posterior is used at the next replanning event.

\subsection{Posterior-Snapshot Planning Surrogate}

In general, future sensing value depends on the belief at the time of measurement,
so non-myopic planning requires predicting belief evolution
along candidate paths, which can be computationally expensive.

We instead restrict planning-time reward construction to the current
measurement-updated posterior snapshot $\mathcal{B}_k$. Define the
planning information available at replanning event $k$ as
\begin{equation}
\eta_k
:=
(\mathcal{B}_k,s_k,\tau_k,t_k).
\label{eq:planning_information}
\end{equation}
For a feasible path $\pi=(v_1,\ldots,v_h)$, define the
posterior-snapshot utility
\begin{equation}
J_h(\pi;\eta_k)
=
\sum_{j=1}^{h}
r\!\left(
v_j,t_{k,j};
\eta_k,\pi_{1:j-1}
\right),
\label{eq:path_utility}
\end{equation}
where
\begin{equation}
\pi_{1:j-1}
=
(v_1,\ldots,v_{j-1}),
\qquad
\pi_{1:0}=\varnothing.
\end{equation}
The stage score $r(\cdot)$ may depend on the current posterior,
candidate arrival time, visitation history, and previously selected
path prefix, but it is constructed without additional prediction of
future posterior beliefs.

\textbf{Problem 1 (Posterior-Snapshot Receding-Horizon Sensing):}
Given the current planning information $\eta_k$, motion graph $G_b$,
and horizon $h$, find
\begin{equation}
    \pi_{k,h}^{\star}
    \in
    \arg\max_{\pi\in\Pi_h(s_k)}
    J_h(\pi;\eta_k),
    \label{eq:path_planning_problem}
\end{equation}
Problem~1 specifies the ideal posterior-snapshot objective.
Section~\ref{sec:method} develops the proposed stage score $r(\cdot)$
and a heuristic online solver for \eqref{eq:path_planning_problem}. Because the solver retains only one incumbent path per vertex and
planning depth while the reward depends on the path prefix through
the zero-reward rule for repeat visits, the returned path
$\widehat{\pi}_{k,h}\in\Pi_h(s_k)$ is not guaranteed to maximize
$\pi_{k,h}^{\star}$. The posterior-snapshot restriction applies only
to planning-time reward construction and does not alter the standard
EnKF forecast--analysis cycle.

\section{Posterior Structure-Guided Receding-Horizon Sensing}
\label{sec:method}
To address Problem~1, we construct a sensing reward from the current
EnKF posterior and combine it with visitation history. Posterior
cross-covariance augments the motion graph for structural scoring,
whereas feasible UAS motion remains constrained to the original graph.
The resulting reward is then used in a receding-horizon graph search
without additional planning-time ensemble rollout.

Shared uncertainty in wind forcing provides a physical motivation
for exploiting posterior cross-covariance. In the ARD model,
spatially separated fire fronts are influenced by the same wind
state $w_n$, which the EnKF estimates jointly with the temperature
field. Ensemble uncertainty in this shared forcing can therefore
induce statistical dependence between non-adjacent regions, with
positive or negative cross-covariances depending on their local
responses. We use posterior cross-covariance magnitudes to identify
candidate couplings for structural sensing evaluation.

\begin{figure*}[t]
    \centering
    \includegraphics[width=1.02\textwidth]{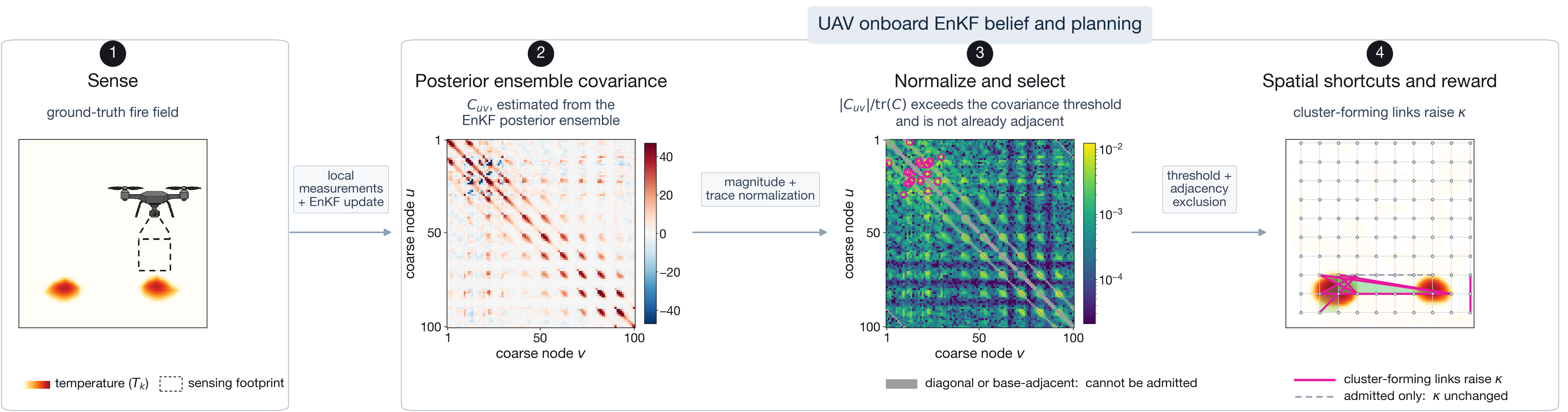}
    \caption{Overview of the proposed posterior-structure-guided sensing
    framework. Local measurements update the EnKF posterior, whose cross-covariance is normalized and thresholded to form non-traversable covariance shortcuts used for LCC-based sensing priority.}
    \label{fig:method_overview}
\end{figure*}

As illustrated in Fig.~\ref{fig:method_overview}, Step~1 shows the UAS
sensing the ground-truth fire field through its local footprint.
Steps~2--4 depict the onboard EnKF belief and planning process: the
posterior ensemble is converted to coarse-grid cross-covariance, whose
magnitude is normalized and thresholded to select non-adjacent node pairs.
The circled entries in Step~3 denote these selected pairs and map to the
nontraversable shortcut edges in Step~4, whose local closure contributes
to the LCC-based sensing priority.

\subsection{Covariance-Augmented Sensing Graph}
\label{sec:cov_graph}

We use a common spatially coarsened representation for motion planning
and posterior-structure evaluation. Each vertex $v\in V$ corresponds to
an aggregated spatial region $\mathcal{R}_v$ and an associated sensing
waypoint. Thus, the traversable vertices of the motion graph and the
vertices on which posterior covariance and LCC are evaluated share the
same spatial discretization. The EnKF itself retains the fine-grid state
representation, while its posterior temperature ensemble is aggregated
onto these planning regions before structural scoring.

Let $N=|V|$, and let
$T_k^{(i),+}\in\mathbb{R}^{N_f}$ denote, for brevity, the temperature
component of posterior ensemble member $\xi_{t_k}^{(i),+}$ available
at replanning event $k$. For each coarse planning vertex $v\in V$, let $\mathcal{R}_v$ denote
the collection of fine-grid cells spatially contained in the coarse
region represented by $v$. The coarse posterior
temperature at vertex $v$ is defined as the average temperature over
those fine-grid cells:
\begin{equation}
z_{k,v}^{(i)}
=
\frac{1}{|\mathcal{R}_v|}
\sum_{\ell\in\mathcal{R}_v}
[T_k^{(i),+}]_{\ell},
\label{eq:coarse_member_component}
\end{equation}
where $\ell$ indexes the fine-grid cells. Collecting the regional
averages over all planning vertices gives
\begin{equation}
z_k^{(i)}
=
\begin{bmatrix}
z_{k,1}^{(i)} &
z_{k,2}^{(i)} &
\cdots &
z_{k,N}^{(i)}
\end{bmatrix}^{\top}
\in\mathbb{R}^{N}.
\label{eq:coarse_member}
\end{equation}
Hence, $z_k^{(i)}$ represents posterior ensemble member $i$ on the
common coarse spatial discretization used by the planner. The corresponding ensemble mean is
\begin{equation}
\bar z_k
=
\frac{1}{N_e}
\sum_{i=1}^{N_e}
z_k^{(i)},
\label{eq:coarse_mean}
\end{equation}
and the aggregated posterior sample covariance is
\begin{equation}
C_k
=
\frac{1}{N_e-1}
\sum_{i=1}^{N_e}
\left(z_k^{(i)}-\bar z_k\right)
\left(z_k^{(i)}-\bar z_k\right)^\top
\in\mathbb{R}^{N\times N}.
\label{eq:coarse_covariance}
\end{equation}
Thus, $C_k$ describes posterior uncertainty directly at the spatial
resolution used for path planning. Its diagonal entries $[C_k]_{vv}$ quantify marginal uncertainty,
whereas $[C_k]_{uv}$ characterizes cross-regional posterior coupling.
Let $M\in\mathbb{R}^{N\times N_f}$ denote the linear averaging
operator from the fine grid to the planning grid. Equivalently,
\begin{equation}
C_k=M\Sigma_{T,k}^{+}M^\top .
\label{eq:covariance_mapping}
\end{equation}
where $\Sigma_{T,k}^{+}$ denotes the fine-grid posterior temperature sample covariance. In implementation, $C_k$ is computed directly
from the aggregated ensemble, so the full fine-grid covariance need
not be formed.

To expose selected posterior dependence between non-adjacent regions to the planner, for
distinct $u,v\in V$ we define the trace-normalized covariance magnitude
\begin{equation}
\chi_k(u,v)
=
\begin{cases}
\dfrac{|[C_k]_{uv}|}
{\operatorname{tr}(C_k)},
& \operatorname{tr}(C_k)>0,\\[2mm]
0,
& \operatorname{tr}(C_k)=0.
\end{cases}
\label{eq:coupling_score}
\end{equation}
Thus, shortcut selection depends on covariance magnitude rather than sign.
For a prescribed threshold $\theta_c>0$, covariance-induced shortcut
edges are defined as
\begin{equation}
E_k^c
=
\left\{
\{u,v\} :
u\neq v,\;
\{u,v\}\notin E_b,\;
\chi_k(u,v)>\theta_c
\right\},
\label{eq:shortcut_set}
\end{equation}
and the covariance-augmented sensing graph is
\begin{equation}
G_k
=
\left(V,E_b\cup E_k^c\right).
\label{eq:augmented_graph}
\end{equation}

Thresholding maps the continuous covariance magnitudes to an
unweighted set of covariance-induced shortcut edges, enabling a
simple and interpretable triangle-based LCC without an additional
edge-weighting rule. Candidate non-adjacent pairs with
$\chi_k(u,v) \le \theta_c$ are excluded from $E_k^c$, limiting
the influence of weak sample cross-covariances on structural
scoring while keeping online computation lightweight.

Both $G_b$ and $G_k$ are therefore defined on the same coarse vertex
set $V$. Their distinction lies only in the edge sets and their roles:
$E_b$ specifies physically feasible UAS transitions, whereas $E_k^c$
represents selected posterior couplings between non-adjacent vertices used exclusively for
structural sensing evaluation. In particular, a covariance-induced
shortcut does not introduce a traversable motion edge.

\subsection{Topology-Guided Sensing Utility}
\label{sec:lcc_utility}
To convert the pairwise posterior couplings in $G_k$ into a node-level
sensing preference, we characterize how covariance-induced edges
interact with the underlying spatial topology.

\begin{assumption}[Base topology]
\label{ass:base_topology}
The motion graph $G_b=(V,E_b)$ is finite, connected, simple,
undirected, and triangle-free, with each vertex $v\in V$
having degree $d_b(v)\ge 2$.
\end{assumption}

The four-neighbor spatial graph considered in this work satisfies the
triangle-free condition. This property is used only to interpret the
structural sensing score; it is not required to define motion
feasibility or posterior covariance.

Let $A_k$ denote the adjacency matrix of $G_k$, and let
\begin{equation}
d_k(v)
=
\sum_{u\in V}[A_k]_{vu}
\label{eq:augmented_degree}
\end{equation}
denote the degree of vertex $v$. Since covariance augmentation only
adds edges, Assumption~\ref{ass:base_topology} implies
$d_k(v)\geq d_b(v)\geq2$ for all $v\in V$. The local clustering
coefficient is therefore
\begin{equation}
\kappa_k(v)
=
\dfrac{(A_k^3)_{vv}}
{d_k(v)\bigl(d_k(v)-1\bigr)},
\qquad v\in V.
\label{eq:lcc_score}
\end{equation}
The numerator $(A_k^3)_{vv}$ equals twice the number of triangles
incident on $v$. Since the base graph is triangle-free, every such
triangle in $G_k$ must contain at least one covariance-induced
shortcut edge.

\begin{lemma}[Shortcut-supported local closure]
\label{lem:shortcut_closure}
Under Assumption~\ref{ass:base_topology}, every triangle in $G_k$
contains at least one edge belonging to $E_k^c$. Let
$T_{k,v}^{(a)}$ denote the number of triangles incident on $v$ that
contain exactly $a$ covariance-induced shortcut edges. Then, for every $v\in V$,
\begin{equation}
\kappa_k(v)
=
\frac{
2\displaystyle\sum_{a=1}^{3}T_{k,v}^{(a)}
}{
d_k(v)\bigl(d_k(v)-1\bigr)
}.
\label{eq:triangle_decomposition}
\end{equation}
\end{lemma}

\begin{proof}
Suppose a triangle in $G_k$ contained no covariance-induced shortcut.
All three of its edges would then belong to $E_b$, implying that the
same triangle exists in $G_b$, which contradicts
Assumption~\ref{ass:base_topology}. Moreover, for a simple undirected
graph, $(A_k^3)_{vv}$ counts every triangle incident on $v$ twice,
corresponding to the two orientations of the associated closed
three-step walk. Partitioning these triangles according to the number
$a\in\{1,2,3\}$ of shortcut edges gives
\eqref{eq:triangle_decomposition}.
\end{proof}

Lemma~1 shows that local closure requires posterior covariance shortcuts. Thresholding selects strong pairwise couplings, while LCC measures the fraction of connected neighbor pairs in neighborhoods formed jointly by these couplings and physical adjacency. Shared wind uncertainty can induce coherent temperature fluctuations across extended or separated fire fronts, motivating our hypothesis that covariance-supported closure can guide sensing. We therefore combine LCC with visitation history as a task-specific structural heuristic without planning-time ensemble rollout. This interpretation does not imply information-gain ordering: physical adjacency need not represent statistical coupling, and the score does not explicitly account for the sensing footprint or measurement noise.

The structural score is combined with visitation history. Using the
visit times $\tau_k(v)$ defined in Sec.~\ref{sec:problem}, for a
candidate arrival time $\vartheta$ define
\begin{equation}
\psi_k(v,\vartheta)
=
1-
\exp\!\left[
-\lambda
\bigl(\vartheta-\tau_k(v)\bigr)_+
\right],
\qquad
\lambda>0,
\label{eq:visitation_factor}
\end{equation}
where $(x)_+=\max\{x,0\}$. The factor $\psi_k(v,\vartheta)\in[0,1)$
increases with time since the last visit to $v$; footprint overlap
does not reset $\tau_k(v)$.

For a candidate path $\pi=(v_1,\ldots,v_h)$, define
\begin{equation}
\mathcal{V}_{j-1}(\pi)
=
\{s_k,v_1,\ldots,v_{j-1}\},
\label{eq:prefix_visited_set}
\end{equation}
as the set of vertices encountered before selecting $v_j$.
Using the arrival time $t_{k,j}$ defined in
\eqref{eq:arrival_time}, the stage utility in
\eqref{eq:path_utility} is
\begin{equation}
\bar r_k(v,t)
=
\kappa_k(v)\,\psi_k(v,t).
\label{eq:reward_value}
\end{equation}

The stage reward is then
\begin{equation}
r\!\left(
v_j,t_{k,j};
\eta_k,\pi_{1:j-1}
\right)
=
\begin{cases}
\bar r_k(v_j,t_{k,j}),
& v_j\notin\mathcal V_{j-1}(\pi),\\[1mm]
0,
& v_j\in\mathcal V_{j-1}(\pi).
\end{cases}
\label{eq:method_stage_reward}
\end{equation}

The reward combines the LCC-based structural score with visitation history. A larger $\kappa_k(v)$ increases the sensing priority of
regions exhibiting covariance-supported local structure, whereas the
time-dependent factor reduces the priority of recently visited regions
and gradually restores it as the elapsed time since the last visit
increases. Repeated traversal remains motion-feasible, but a vertex
receives reward only upon its first occurrence within a candidate path.

During one planning cycle, $C_k$, $G_k$, $\kappa_k$, and the recorded
last-visit times $\tau_k(v)$ are held fixed, while candidate arrival
times and path prefixes vary across trajectories. Hence, multi-step
lookahead resolves feasible motion and visitation order under the
current posterior structure rather than forecasting future posterior
covariance.

\subsection{Graph-Constrained Heuristic Search}
\label{sec:path_search}

To approximately solve Problem~1, Algorithm~\ref{alg:planner} uses a
heuristic graph search adapted from Ford et
al.~\cite{Ford2025WildlandFireMonitoring}. Paths are expanded only along $G_b$, with each coarse-graph transition
executed on the fine grid along the corresponding edge direction.
One incumbent path is retained per terminal vertex and planning depth,
limiting each call to $O(h|E_b|)$ path expansions. However, the no-repeat rule lets two paths reaching the
same vertex at the same depth differ in future reward. The compression
therefore breaks the optimal substructure required for exact dynamic
programming, so the returned path $\widehat{\pi}_{k,h}$ is not
guaranteed to be optimal for Problem~1.

The structural reward is active only when the thresholded
covariance produces a local closure in the augmented graph. When no waypoint within $h$ transitions has nonzero LCC, the reward
provides no path preference, and ties are resolved deterministically by
the fixed vertex and neighbor ordering. This simple fallback, without an
exploration reward, isolates the effect of posterior-structure
guidance. Other fallback policies, such as posterior-variance seeking or prior-based
coverage, can be substituted without changing the covariance graph.

\begin{algorithm}[!t]
\caption{Heuristic Posterior-Structure-Guided Receding-Horizon Search}
\label{alg:planner}
\begin{algorithmic}[1]

\Require Planning information
$\eta_k=(\mathcal B_k,s_k,\tau_k,t_k)$,
motion graph $G_b=(V,E_b)$,
travel times $d$,
planning horizon $h$,
threshold $\theta_c$,
and revisit parameter $\lambda$

\Ensure Heuristic path
$\widehat{\pi}_{k,h}\in\Pi_h(s_k)$
and committed waypoint $a_k$

\State Aggregate $\mathcal B_k$ onto the planning vertices and compute $C_k$
\State Construct $E_k^c$ and $G_k$ using
       \eqref{eq:coupling_score}--\eqref{eq:augmented_graph}
\State Compute $\kappa_k(v)$ for all $v\in V$

\State $D_0(v)\gets-\infty$ for all $v\in V$
       \Comment{$D$: incumbent utility}
\State $D_0(s_k)\gets 0$, $P_0(s_k)\gets\varnothing$,
       $\vartheta_0(s_k)\gets t_k$
       \Comment{$P$: prefix; $\vartheta$: arrival}

\For{$j=1,\ldots,h$}
    \State $D_j(v)\gets-\infty$ for all $v\in V$

    \For{$u\in V$ in fixed vertex order such that
          $D_{j-1}(u)>-\infty$}

        \For{$v\in\mathcal N_b(u)$ in fixed neighbor order}
            \Comment{$\mathcal N_b$: physical neighbors}

            \State $\tilde t
            \gets
            \vartheta_{j-1}(u)+d(u,v)$

            \State $\tilde D
            \gets
            D_{j-1}(u)
            +
            r\!\left(
            v,\tilde t;
            \eta_k,P_{j-1}(u)
            \right)$

            \If{$\tilde D\geq D_j(v)$}
                \State $D_j(v)\gets\tilde D$
                \State $P_j(v)\gets P_{j-1}(u)\oplus v$
                       \Comment{$\oplus$: append}
                \State $\vartheta_j(v)\gets\tilde t$
            \EndIf

        \EndFor
    \EndFor
\EndFor

\State $\widehat v_h
\gets
\text{first maximizer of }D_h(v)
\text{ in fixed vertex order}$

\State $\widehat{\pi}_{k,h}
\gets
P_h(\widehat v_h)$

\State $a_k
\gets
[\widehat{\pi}_{k,h}]_1$

\State \Return
$\widehat{\pi}_{k,h},\,a_k$

\end{algorithmic}
\end{algorithm}

\section{RESULTS and DISCUSSION}
\subsection{Simulation Setup and Evaluation Protocol}
\label{sec:experiment}

The wildfire and EnKF implementation follows the formulations
described in Sec.~\ref{sec:problem}. The fine computational grid contains $52\times52$ cells, with
the temperature and fuel state vectors defined on the
$N_f=50\times50=2500$ interior cells.
Each fine-grid cell has a side length of $1~\mathrm{m}$,
corresponding to a $50~\mathrm{m}\times50~\mathrm{m}$
interior monitoring region. The posterior temperature ensemble contains
$N_e=128$ members. For planning, the interior domain is partitioned into
a $10\times10$ graph with $N=100$ sensing regions. Each planning vertex
represents a non-overlapping $5\times5$ block of fine-grid cells, i.e., a
$5~\mathrm{m}\times5~\mathrm{m}$ spatial region, and its coarse posterior
temperature is obtained by arithmetic averaging over the corresponding
25 cells. Thus, the coarse planning representation forms an exact
partition of the interior wildfire domain. Two simulated wildfire
scenarios are considered to evaluate the planners under distinct fire
geometries and spatial configurations.

The UAS is assumed to travel at a constant speed of $1~\mathrm{m/s}$.
Accordingly, movement between adjacent planning regions requires
approximately $5~\mathrm{s}$, consistent with the five simulation steps
assigned to each graph transition. Each closed-loop monitoring trial is
simulated for $1000~\mathrm{s}$. All numerical
experiments were conducted on a workstation equipped with an Intel Core
Ultra~9 285K processor and 32~GB of RAM.

The planning horizon is fixed to $h=5$, whereas the myopic planner uses \(h=1\). All planners execute one graph transition before replanning, corresponding to \(e=1\). Each graph transition corresponds to
five wildfire simulation steps. The revisit-rate parameter is
$\lambda=0.01$. The EnKF uses Gaspari-Cohn localization with parameter
$c=10$ fine grids. At each sensing location, the measurement footprint contains an
$11\times11$ block of temperature measurements together with the
two-dimensional wind observation. The covariance-shortcut threshold is set to
\begin{equation}
\theta_c=\frac{1}{N}.
\label{eq:threshold_choice}
\end{equation}

Under the trace normalization in \eqref{eq:coupling_score}, this is
equivalent to
\begin{equation}
|[C_k]_{uv}|>
\frac{\operatorname{tr}(C_k)}{N},
\label{eq:threshold_interpretation}
\end{equation}

so that a covariance-induced edge is retained only when its covariance
magnitude exceeds the mean diagonal entry of $C_k$. The criterion
therefore adapts to the overall scale of the posterior covariance without
requiring an absolute covariance threshold. For $N=100$,
$\theta_c=0.01$. This is a relative magnitude criterion rather than a
statistical significance test, and its interpretation depends on the
planning-grid resolution through $N$. 

\subsection{Representative Closed-Loop Planning Behavior}

Four planning configurations are considered. The first is a
forecast-variance baseline (DP) adapted
from~\cite{Ford2025WildlandFireMonitoring}, with planning horizon
$h=5$ and one-waypoint commitment $e=1$.
This configuration provides the closest comparison to the proposed
planner because both methods use the same motion horizon, replanning
frequency, EnKF configuration, and physical motion graph, while differing
primarily in how the sensing reward is constructed.

We additionally evaluate a myopic greedy forecast-variance
planner with $h=1$ and $e=1$, which selects the highest-reward
adjacent waypoint at each replanning event. This myopic
baseline~\cite{Lodel2022Where} assesses the benefit of
multi-step motion lookahead through comparison with its
$h=5$ counterpart. For a controlled comparison, both
forecast-variance planners use the same visitation factor~(24)
and repeat-visit rule~(27) as the proposed planner.

To assess the contribution of posterior structure beyond
marginal variance, we include a posterior-variance (PV)
ablation that replaces $\kappa_k(v)$ in (26) with the
variance of the same coarse temperature state:
\[
\bar r_k^{\mathrm{PV}}(v,t)
= [C_k]_{vv}\,\psi_k(v,t).
\]
The ablation retains $h=5$, $e=1$, the repeat-visit rule~(27),
and the same search procedure and EnKF configuration. Both PV
and the proposed planner use the current posterior without
planning-time ensemble rollout.

\begin{figure*}[t]
    \centering
    \includegraphics[width=0.9\textwidth]{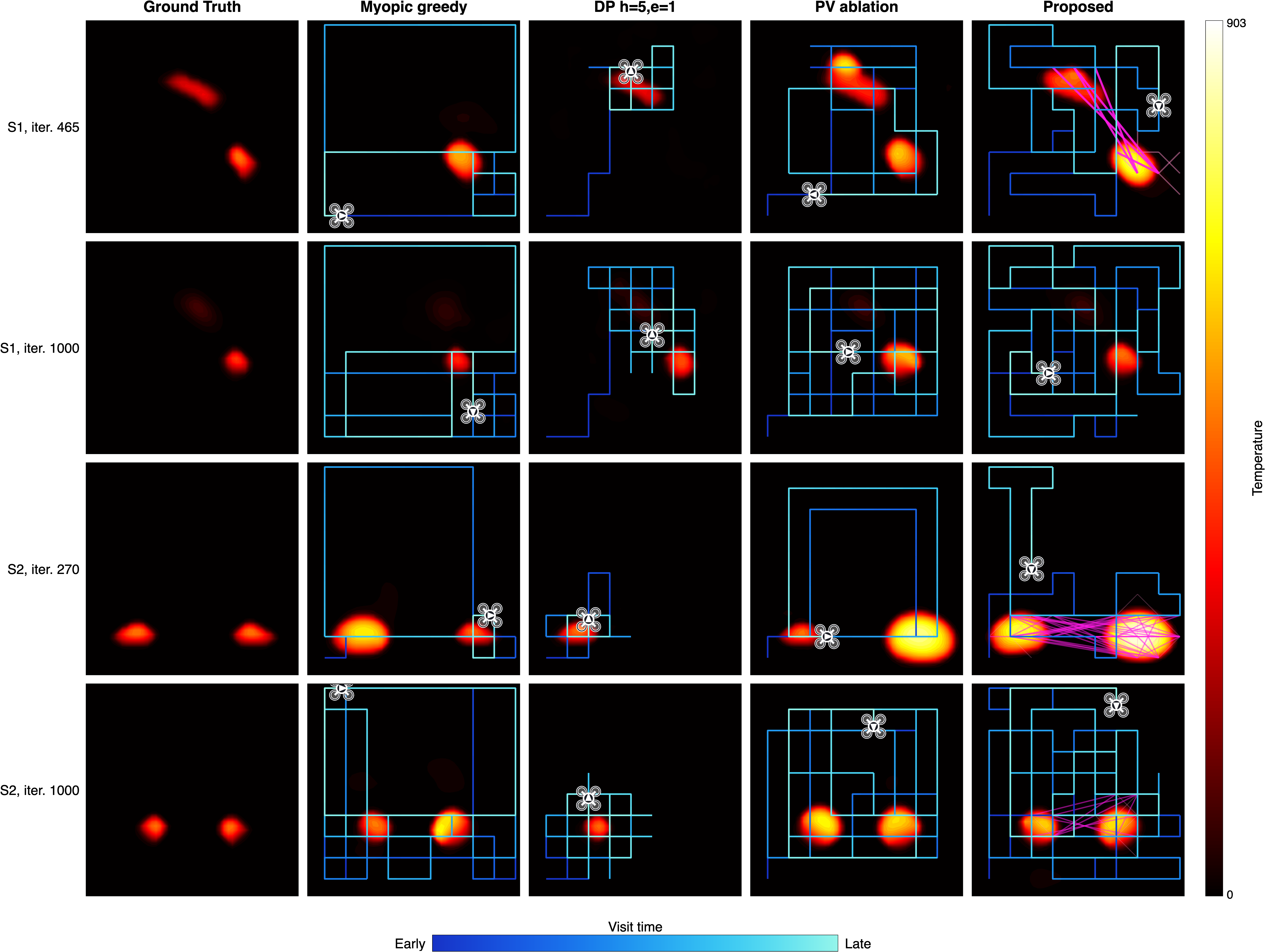}
    \caption{Representative closed-loop sensing trajectories in two
    wildfire scenarios. Columns show the ground-truth temperature field,
    myopic greedy ($h=1,e=1$), forecast-variance DP, PV ablation, and
    the proposed planner ($h=5,e=1$ for the latter three).
    Rows show intermediate and final iterations for each scenario.
    Trajectory colors indicate visit time from early to late;
    magenta lines denote selected non-traversable covariance shortcuts
    used for structural scoring.}
    \label{fig:trajectory_comparison}
\end{figure*}

Fig.~\ref{fig:trajectory_comparison} shows representative
closed-loop trajectories in the two wildfire scenarios.
Each row corresponds to a fixed scenario and iteration.
Columns show the ground-truth field, the myopic greedy
baseline, the forecast-variance DP planner, the PV ablation,
and the proposed planner, respectively.

The four planners exhibit different spatial sensing patterns.
The myopic greedy planner makes broad excursions away from active
fire regions, whereas forecast-variance DP concentrates sensing locally.
PV and the proposed planner distribute visits across separated
fire regions. In Scenario~2, both visit the two fire regions
while DP remains near the left one. With the horizon, search
procedure, and visitation rules matched for these three
multi-step planners, the trajectories illustrate the sensing
behaviors associated with different reward formulations.
Magenta lines depict selected non-traversable covariance
shortcuts contributing to the LCC-based reward.

\subsection{Quantitative Monitoring Performance and Planning Time}

We evaluate the planners using the temperature-field error norm,
fire-region RMSE, ignition-region sensing rate, posterior total
variance, and planning time. The field-error norm is the Euclidean
norm between the posterior-mean and ground-truth temperature fields,
while fire-region RMSE is computed over ground-truth cells whose
relative temperature exceeds the ignition threshold
$T_{\mathrm{pc}}=150~\mathrm{K}$. The ignition-region sensing rate is
the percentage of coarse regions ignited by the evaluation checkpoint
that have subsequently intersected the UAS sensing footprint. Posterior total variance is reported as a secondary uncertainty
metric. Results are averaged over 50 seeds with independent
initial ensembles and noise realizations, while sharing the same
deterministic ground truth; planning times are reported as means only.

Table~I compares the four planners in both scenarios. The
forecast-variance planner, DP ($h=5,e=1$), achieves the lowest
field-error norm, whereas the proposed planner yields the lowest
fire-region RMSE and posterior total variance. Relative to DP, the
proposed planner reduces fire-region RMSE by 12.5\% and 25.1\% in
Scenarios~1 and 2, respectively. The PV ablation further shows that
the proposed planner reduces the field-error norm by 6.2\% and
8.2\%, respectively, and fire-region RMSE by approximately 12.3\%
in both scenarios. These results support the benefit of the
structural reward over marginal-variance seeking for estimation in
the tested scenarios.

The proposed planner achieves ignition-region sensing rates of
99.1\% and 99.7\%, compared with 77.3\% and 64.4\% for DP. PV
attains slightly higher rates of 99.8\% and 100.0\%, illustrating a
trade-off between sensing coverage and estimation accuracy. The
proposed planner requires 1.24--1.25 ms per simulation iteration,
compared with 278--285 ms for DP and approximately 57 ms for the
myopic baseline, corresponding to approximately 222--230-fold and
46-fold reductions in planning time, respectively. PV is the least
expensive at 0.43--0.44 ms per iteration; the structural reward
therefore improves estimation at a higher computational cost than
direct posterior-variance scoring.

\begin{table}[t]
\centering
\caption{Quantitative comparison. Values are reported as mean
$\pm$ standard deviation over 50 seeds, except planning times,
which are means.}
\label{tab:quantitative_results}
\scriptsize
\setlength{\tabcolsep}{2.8pt}
\begin{tabular}{lcccc}
\toprule
Metric & Myopic greedy & DP $h=5$ & PV & Proposed \\
\midrule

\multicolumn{5}{c}{\textit{Scenario 1 (Original Fire)}}\\
Field-error norm
    & 5591$\pm$1742
    & \textbf{2855$\pm$239}
    & 4079$\pm$441
    & 3828$\pm$192 \\
Fire-region RMSE
    & 247.8$\pm$36.8
    & 200.6$\pm$14.9
    & 200.2$\pm$11.9
    & \textbf{175.5$\pm$8.0}\\
Total temp. variance [$10^3$]
    & 495.1$\pm$664.0
    & 181.2$\pm$17.0
    & 166.7$\pm$18.4
    & \textbf{155.0$\pm$12.1}\\
Ignition-region sensing [\%]
    & 98.1$\pm$4.3
    & 77.3$\pm$6.7
    & \textbf{99.8$\pm$0.7}
    & 99.1$\pm$1.5 \\
Planning [ms/iter.]
    & 57.04
    & 285.39
    & \textbf{0.44}
    & 1.24 \\
\midrule

\multicolumn{5}{c}{\textit{Scenario 2 (TwoStrips Fire)}}\\
Field-error norm
    & 6476$\pm$1487
    & \textbf{1879$\pm$117}
    & 3608$\pm$404
    & 3311$\pm$509 \\
Fire-region RMSE
    & 252.1$\pm$29.7
    & 245.6$\pm$10.9
    & 209.7$\pm$15.7
    & \textbf{184.0$\pm$13.9}\\
Total temp. variance [$10^3$]
    & 571.5$\pm$298.5
    & 246.7$\pm$7.1
    & 220.4$\pm$46.5
    & \textbf{201.8$\pm$35.2}\\
Ignition-region sensing [\%]
    & \textbf{100.0$\pm$0.0}
    & 64.4$\pm$8.4
    & \textbf{100.0$\pm$0.0}
    & 99.7$\pm$1.4 \\
Planning [ms/iter.]
    & 57.06
    & 278.00
    & \textbf{0.43}
    & 1.25 \\
\bottomrule
\end{tabular}
\end{table}
\section{CONCLUSIONS}

This work presented a posterior-structure-guided receding-horizon
planner for active wildfire monitoring. The method constructs a
covariance-augmented sensing graph from the measurement-updated EnKF
posterior and uses LCC to guide multi-step sensing without
planning-time ensemble rollout. The reward is a structural heuristic
rather than an information-gain measure and may not capture all
informative covariance patterns. In the tested scenarios, the
proposed planner achieves lower fire-region RMSE and higher
ignition-region sensing rates than the multi-step forecast-variance
planner at over two orders of magnitude lower planning time, while
the latter retains a lower field-error norm. The proposed planner
also improves estimation accuracy over the myopic and PV baselines,
although PV remains faster and achieves slightly higher
ignition-region sensing rates. Future work will extend this framework
to multi-UAS planning with coordinated sensing assignments and
trajectories. 

\section*{Acknowledgments}
Generative AI tools (\texttt{ChatGPT}) were used for language
editing and code-debugging suggestions. All AI-assisted content was
reviewed and verified by the authors, who take full responsibility for
the final content.

\bibliographystyle{IEEEtran} %
\bibliography{references} 

\begin{thebibliography}{10}
\providecommand{\url}[1]{#1}
\csname url@samestyle\endcsname
\providecommand{\newblock}{\relax}
\providecommand{\bibinfo}[2]{#2}
\providecommand{\BIBentrySTDinterwordspacing}{\spaceskip=0pt\relax}
\providecommand{\BIBentryALTinterwordstretchfactor}{4}
\providecommand{\BIBentryALTinterwordspacing}{\spaceskip=\fontdimen2\font plus
\BIBentryALTinterwordstretchfactor\fontdimen3\font minus \fontdimen4\font\relax}
\providecommand{\BIBforeignlanguage}[2]{{%
\expandafter\ifx\csname l@#1\endcsname\relax
\typeout{** WARNING: IEEEtran.bst: No hyphenation pattern has been}%
\typeout{** loaded for the language `#1'. Using the pattern for}%
\typeout{** the default language instead.}%
\else
\language=\csname l@#1\endcsname
\fi
#2}}
\providecommand{\BIBdecl}{\relax}
\BIBdecl

\bibitem{merino2012uas}
L.~Merino, F.~Caballero, J.~R.~M. de~Dios, I.~Maza, and A.~Ollero, ``An unmanned aircraft system for automatic forest fire monitoring and measurement,'' \emph{Journal of Intelligent and Robotic Systems}, vol.~65, pp. 533--548, 2012.

\bibitem{casbeer2005forest}
D.~W. Casbeer, R.~W. Beard, T.~W. McLain, S.-M. Li, and R.~K. Mehra, ``Forest fire monitoring with multiple small {UAVs},'' in \emph{Proceedings of the American Control Conference (ACC)}, 2005, pp. 3530--3535.

\bibitem{mandel2008wildland}
J.~Mandel, L.~S. Bennethum, J.~D. Beezley, J.~L. Coen, C.~C. Douglas, M.~Kim, and A.~Vodacek, ``A wildland fire model with data assimilation,'' \emph{Mathematics and Computers in Simulation}, vol.~79, no.~3, pp. 584--606, 2008.

\bibitem{mandel2009fires}
J.~Mandel, J.~D. Beezley, J.~L. Coen, and M.~Kim, ``Data assimilation for wildland fires,'' \emph{IEEE Control Systems Magazine}, vol.~29, no.~3, pp. 47--65, 2009.

\bibitem{bailonruiz2022realtime}
R.~Bailon-Ruiz, A.~Bit-Monnot, and S.~Lacroix, ``Real-time wildfire monitoring with a fleet of {UAVs},'' \emph{Robotics and Autonomous Systems}, vol. 152, p. 104071, 2022.

\bibitem{pham2020distributed}
H.~X. Pham, H.~M. La, D.~Feil-Seifer, and M.~Deans, ``A distributed control framework of multiple unmanned aerial vehicles for dynamic wildfire tracking,'' \emph{IEEE Transactions on Systems, Man, and Cybernetics: Systems}, vol.~50, no.~4, pp. 1537--1548, 2020.

\bibitem{Seraj2020WildfireActiveSensing}
E.~Seraj and M.~C. Gombolay, ``Coordinated control of {UAVs} for human-centered active sensing of wildfires,'' in \emph{2020 American Control Conference (ACC)}, 2020, pp. 1845--1852.

\bibitem{seraj2022multiuav}
E.~Seraj, A.~Silva, and M.~Gombolay, ``Multi-{UAV} planning for cooperative wildfire coverage and tracking with quality-of-service guarantees,'' \emph{Autonomous Agents and Multi-Agent Systems}, vol.~36, no.~2, p.~39, 2022.

\bibitem{evensen1994sequential}
G.~Evensen, ``Sequential data assimilation with a nonlinear quasi-geostrophic model using {Monte Carlo} methods to forecast error statistics,'' \emph{Journal of Geophysical Research}, vol.~99, no.~C5, pp. 10\,143--10\,162, 1994.

\bibitem{Ford2025WildlandFireMonitoring}
B.~Ford, M.~Kumar, A.~Sel, Z.~M. Kassas, and X.~Yu, ``Autonomous wildland fire monitoring through integrated {UAS} path planning and sensor fusion,'' in \emph{2025 American Control Conference (ACC)}, 2025, pp. 444--449.

\bibitem{Lodel2022Where}
M.~Lodel, B.~F. de~Brito, {\'A}.~Serra-G{\'o}mez, L.~Ferranti, R.~Babu{\v{s}}ka, and J.~Alonso-Mora, ``Where to look next: Learning viewpoint recommendations for informative trajectory planning,'' in \emph{2022 IEEE International Conference on Robotics and Automation (ICRA)}, 2022, pp. 4466--4472.

\bibitem{Kantaros2019NonMyopic}
Y.~Kantaros, B.~Schlotfeldt, N.~Atanasov, and G.~J. Pappas, ``Asymptotically optimal planning for non-myopic multi-robot information gathering,'' in \emph{Robotics: Science and Systems XV}, 2019.

\bibitem{Prentice2009BeliefRoadmap}
S.~Prentice and N.~Roy, ``The belief roadmap: Efficient planning in belief space by factoring the covariance,'' \emph{The International Journal of Robotics Research}, vol.~28, no. 11--12, pp. 1448--1465, 2009.

\bibitem{Kopitkov2019IncrementalCovariance}
D.~Kopitkov and V.~Indelman, ``General-purpose incremental covariance update and efficient belief space planning via a factor-graph propagation action tree,'' \emph{The International Journal of Robotics Research}, vol.~38, no.~14, pp. 1644--1673, 2019.

\bibitem{Elimelech2022BeliefSparsification}
K.~Elimelech and V.~Indelman, ``Simplified decision making in the belief space using belief sparsification,'' \emph{The International Journal of Robotics Research}, vol.~41, no.~5, pp. 470--496, 2022.

\bibitem{Kitanov2024TopologicalBSP}
A.~Kitanov and V.~Indelman, ``Topological belief space planning for active {SLAM} with pairwise gaussian potentials and performance guarantees,'' \emph{The International Journal of Robotics Research}, vol.~43, no.~1, pp. 69--97, 2024.

\bibitem{Zhitnikov2025NoCompromise}
A.~Zhitnikov, O.~Sztyglic, and V.~Indelman, ``No compromise in solution quality: Speeding up belief-dependent continuous partially observable markov decision processes via adaptive multilevel simplification,'' \emph{The International Journal of Robotics Research}, vol.~44, no.~2, pp. 157--195, 2025.

\bibitem{Atanasov2014InformationAcquisition}
N.~Atanasov, J.~L. Ny, K.~Daniilidis, and G.~J. Pappas, ``Information acquisition with sensing robots: Algorithms and error bounds,'' in \emph{2014 IEEE International Conference on Robotics and Automation (ICRA)}, 2014, pp. 6447--6454.

\end{thebibliography}

\end{document}